\documentclass[letterpaper, 10 pt, conference]{ieeeconf}  

\IEEEoverridecommandlockouts                              

\usepackage{cite}
\usepackage{amsmath,amssymb,amsfonts}

\usepackage[hidelinks]{hyperref}

\usepackage{cleveref}
\crefname{figure}{Fig.}{Figs.}
\crefname{table}{Table}{Tabs.}
\crefname{equation}{Eq.}{Eqs.}

\usepackage{algorithmic}
\usepackage{graphicx}
\usepackage{textcomp}
\usepackage{xcolor}
\usepackage{multirow}
\usepackage{physics}
\usepackage[para]{threeparttable}
\usepackage[inkscapeformat=png]{svg}
\usepackage{tabularx}
\usepackage{float}
\usepackage{soul}
\usepackage{gensymb}
\usepackage{booktabs}

\usepackage{booktabs}
\usepackage{makecell}

\usepackage{bm}
\usepackage{glossaries}
\usepackage{subfiles}
\usepackage[separate-uncertainty = true, detect-weight = true, mode = text]{siunitx}

\makeglossaries

\newacronym{alt}{ALT}{Aggregated Linear Trend}
\newacronym{aps}{APS}{Air Pressure Sensors}
\newacronym{auc}{AUC}{Area Under the Curve}
\newacronym{bc}{BC}{Behaviour cloning}
\newacronym{cnn}{CNN}{Convolutional Neural Network}
\newacronym{cs}{CS}{Configuration Space}
\newacronym{dl}{DL}{Deep Learning}
\newacronym{dp}{DP}{Diffusion Policy}
\newacronym{ds}{DS}{Dynamical System}
\newacronym{dof}{DOF}{Degrees Of Freedom}
\newacronym{eef}{EEF}{End Effector}
\newacronym{fea}{FEA}{Fluidic Elastomeric Actuators}
\newacronym{fov}{FOV}{Field Of View}
\newacronym{fdf}{FDF}{Fruit Detachment Force}
\newacronym{gmr}{GMR}{Gaussian Mixture Regression}
\newacronym{ihc}{IHC}{In-Hand camera}
\newacronym{il}{IL}{Imitation Learning}
\newacronym{ik}{IK}{Inverse Kinematics}
\newacronym{gmm}{GMM}{Gaussian Mixture Model}
\newacronym{lfd}{LFD}{Learning From Demonstrations}
\newacronym{lstm}{LSTM}{Long Short Term Memory}
\newacronym{ml}{ML}{Machine Learning}
\newacronym{mse}{MSE}{Mean Squared Error}
\newacronym{ode}{ODE}{Ordinary Differential Equation}
\newacronym{rl}{RL}{Reinforcement Learning}
\newacronym{rfc}{RFC}{Random Forest Classifier}
\newacronym{rnn}{RNN}{Recurrent Neural Network}
\newacronym{sfh}{SFH}{Selective Fruit Harvesting}
\newacronym{sah}{SAH}{Selective Apple Harvesting}
\newacronym{sma}{SMA}{Shape Memory Alloy}
\newacronym{tcp}{TCP}{Tool Center Point}
\newacronym{tof}{TOF}{Time Of Flight}

\title{\LARGE \bf

Learning from kinodynamic demonstrations for robotic selective fruit harvesting

\author{Alejandro Velasquez$^{1}$, Cindy Grimm$^{1}$, Joseph R. Davidson$^{1}$ 
\thanks{This work was supported by the Washington Tree Fruit Research Commission and USDA-NIFA under Award No. 2023-67021-38908.}
\thanks{$^1$Collaborative Robotics and Intelligent Systems (CoRIS) Institute, Oregon State University, Corvallis OR 97331, USA {\tt\footnotesize \{velasale, cindy.grimm, joseph.davidson\}@oregonstate.edu}}
}
}

\begin{document}


\maketitle
\thispagestyle{empty}
\pagestyle{empty}

\begin{abstract}
Selective fruit harvesting is a multi-phase task that involves complex perception and motion. The picking process consists of three distinct stages, with different perception modalities for each. During approach the primary modality is visual, while establishing the grasp and the actual picking motion are driven by tactile/force feedback. We propose using learning from demonstration to teach a robot to pick apples with a gripper custom-designed for the task. Because the touch sensing modalities for the robot are different than human ones (air pressure and wrist force-torque) we use a puppeteering approach for collecting demonstrations. 
We collected over $374$ kinesthetic demonstrations using a physical apple proxy that has similar physical characteristics to a real apple pick. We then train three \gls{lstm} models to predict the \gls{eef} twist, one for each phase. The approach phase uses visual (in-hand camera plus time of flight) data, while the grasp and pick phase primarily use force-torque measured at the wrist. We trained the \gls{lstm} models on a subset of data, and evaluated the models on the remaining subset. The trained models were then tested by performing novel end-to-end pick sequences.
In in-lab trials, we achieved success rates of $95\%$, $88\%$, and $97\%$ for the approach, contact, and pick phases, respectively, and $83\%$ for the full harvest cycle. 
\end{abstract}


\section{Introduction}
%

Fruit harvesting is a multi-stage process that involves multiple sensing modalities across three phases (approach, contact/establishing the grasp, and picking). From the moment a human approaches the fruit with their arm, until the fruit is successfully picked, motions are dictated by a combination of visual, tactile, and force feedback. Vision prevails during the approach to the fruit, tactile sensing becomes critical during the contact and grasp phase, and force feedback predominates during the pick. Humans excel at these type of tasks that integrate complex perception and motion. Training robots to effectively replicate this sensor-driven coordination has been a long-standing goal of the robotics community and remains full of challenges.

\begin{figure}[!pt]
    \centering
    \includegraphics[width=1.0\linewidth]{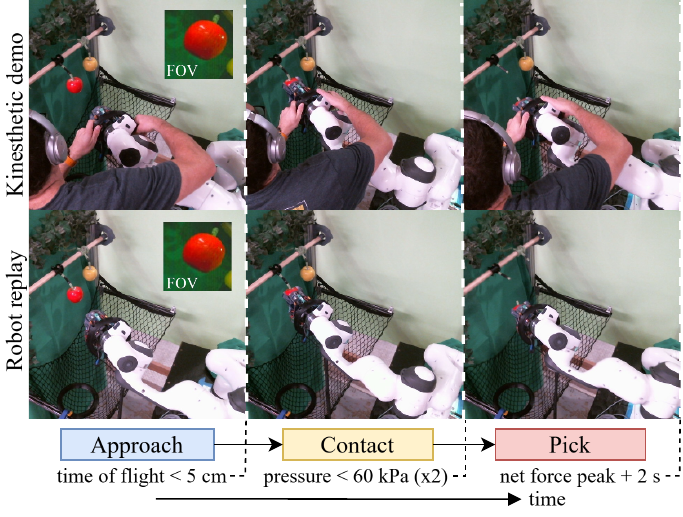}
    \caption{\textit{Top}: Frame sequence of a kinesthetic demonstration of an apple pick using a physical proxy that mimics the dynamics of real apple-tree mechanics. The user controls the robotic arm using a steering wheel attached to the \gls{eef}. Actuation of the gripper is automated. The user is responsible for keeping the apple in view during the approach, and varying both the approach direction and picking motion. \textit{Bottom}: The training data is collected by re-playing the user's kinematic demonstration, in order to collect force-torque data the robot would experience when performing the task autonomously.
    }
    \label{fig:intro}
\end{figure}

One particular challenge with dexterous manipulation in agricultural settings such as orchards is environmental variability, including occlusions from vegetation, differences in fruit shape, color, pose, etc., and complex plant architectures with variable mechanical properties (e.g., stiff limbs vs compliant leaves). These variations affect how a robot should approach, contact and pick the fruit. More specifically, the approach trajectory requires fruit localization, collision avoidance, and planning an effective grasp pose. Establishing a stable grasp depends on the fruit pose relative to the gripper and (for the gripper used here) ensuring the fruit is held by the suction cups before stabilizing the grasp with semi-rigid fingers. An effective pick trajectory depends on how the fruit is attached to the tree --- motions that try to pull the apple stem off (instead of ``peeling'' it off the spur) require substantially more force. Several different pick patterns have been defined in order to reduce fruit detection forces~\cite{Fan2021, bu_design_2022,Li2016, Davidson2016,tong_understanding_nodate, ji_new_2024}. These open-loop controllers with pre-defined picking motions have dominated the literature in part because of the challenges in perception and environmental variability. In this paper we propose learning a closed-loop, three-phase controller that aims to reliably detach the fruit without causing damage to the tree or shaking nearby fruit off.  

One effective alternative to hard-coding robot motion is a \gls{lfd} approach, also known as \gls{il} or \gls{bc}. The demonstrations are provided by agents, that ``know'' how to perform the task. Provided the agent's demonstrations sufficiently cover the task workspace, a learned model can be fit to this (relatively) small data set. Examples of robots performing complex tasks with smooth motions include cloth folding and dish washing~\cite{chi_universal_2024}. If the demonstrations are conducted in the sensor/actuation space of the robot this further simplifies the learning task. Agriculture robotics is a domain where this approach can be particularly effective, enabling transfer of complex human manipulation skills to robots. Current examples implement \gls{lfd} in harvesting for peppers, strawberries and apple crops \cite{fei_learning_2026,van_de_ven_using_2024,kim_autonomous_2025}.


Most of the \gls{lfd} examples found in the literature use visuo-motor policies \cite{ravichandar_recent_2020}. However, during the contact and pick phases the primary useful perception data is force/torque-feedback from the robot's wrist. Although an external camera pointed at the apple could (theoretically) detect mechanical forces from motions of branches, etc, in practice most of the view would be occluded by leaves which move in the wind. Our fundamental research question is: \textit{Is force/tactile feedback sufficient for learning contact and pick motions? Is there additional data (eg, estimated apple position) which can improve outcomes?}

\begin{figure*}[!t]
    \centering
     \vspace{0.5cm}
    \includegraphics[width=0.95\linewidth]
    {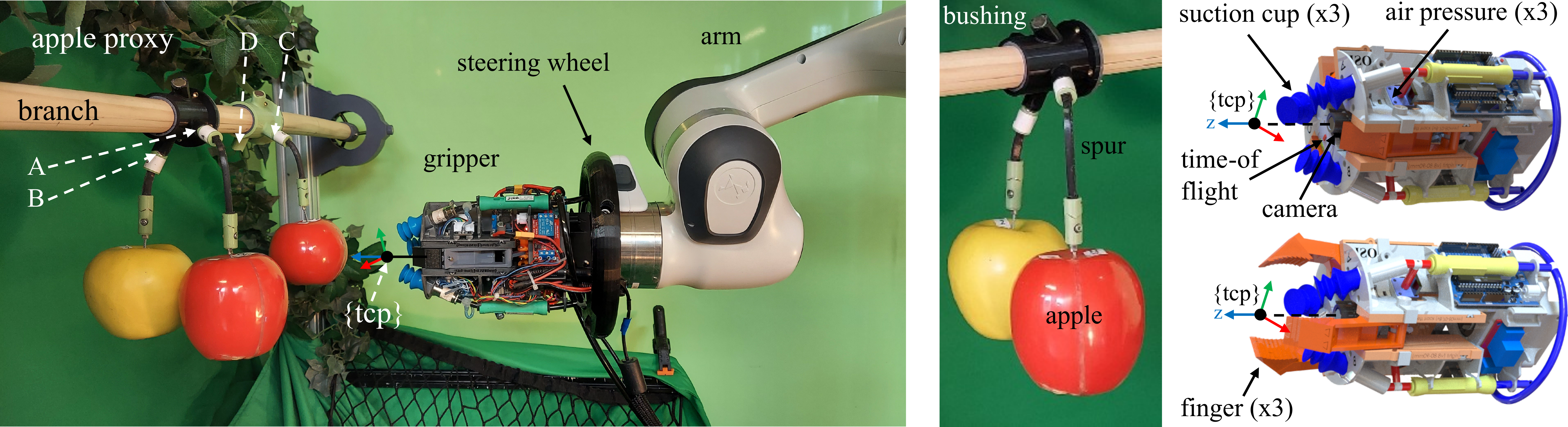}   
    \caption{Robotic system. \textit{Left:} Robotic arm, with gripper using the apple proxy \cite{Velasquez2022,Miranda-2025} \textit{Middle:} Bushing, apple and spur detail. The bushing has four magnets evenly distributed on its mid-plane; each magnet is placed with a different pitch angle ($45\degree$, $60\degree$, $75\degree$ and $90\degree$). This allows the placement of the spur at four different poses. Each spur has a magnet embedded within PLA on both ends and a flexible TPU body. The spur body and the magnet on the apple side are varied to meet different stiffness and fruit detachment forces. \textit{Right:} $3$D render of the robotic gripper from \cite{Velasquez2025}. The gripper tandem actuation involves first activating the suction cups to engage the fruit, followed by cam-driven fingers that secure it. The gripper is also equipped with in-hand perception (camera, time of flight, and air pressure). The tool central point (TCP) is located at $22$~cm from the gripper base along the z-axis.}
    \label{fig:met_roboticsystem}
\end{figure*}

Each of our demonstrations is an end-to-end pick, from approach to grasp to pick (\cref{fig:intro}) using a $7$~\gls{dof} arm equipped with the gripper from\cite{Velasquez2025}. We added a ``steering wheel'' just behind the gripper to make it easier for the human to control the end-effector's position and orientation. The gripper is actuated automatically; the air pressure for the suction cups is activated when the apple is within $5$~cm, and the fingers deployed once two of the suction cups are engaged. The fingers stabilize the grasp, essentially producing a rigid connection between the apple and the gripper. We use a modified version of the ``fake" apple proxy from \cite{Velasquez2022} that mimics the physics of a real apple, but enables repeatable demonstrations and controlled apple-branch dynamics (\cref{fig:met_roboticsystem}). Altogether, we collect $374$ demonstrations.

In this work we address the effects of using different perception modalities and  models on learning trajectories for each of the three phases. Our evaluation criteria was based on how effective the learned models were at estimating the 6-DOF pose changes on unseen data. We then validate the best performing model on the robot.



Our main contributions are:
\begin{itemize}
    \item A kinematic- and dynamic-based demonstration pipeline for selective fruit harvesting.
    \item An evaluation of different perception modalities for each phase of the harvest pipeline.
    \item Evaluation of the best learned control policies on the physical robot.
\end{itemize}

    
            


\section{Related Work}
\label{ch:related_work}
\gls{lfd} is a promising technique for teaching robots how to perform task(s) in unstructured environments with high dimensional state spaces. While fruit harvesting is a good candidate for \gls{lfd}, there exist only a few examples in the literature. Additionally, most of the prior work is based on visual-motor policies that do not incorporate sensing about the contact phase of the task. We therefore focus on related work in applying \gls{lfd} to agricultural tasks.

\subsection{LFD in agriculture}
The research community has used \gls{lfd} in agriculture using different robotic systems and across different crops. In \cite{fei_learning_2026}, the authors use \gls{lfd} to train a $4$~\gls{dof} robotic arm to harvest strawberries in clusters. They leverage visual information from $550$ human-teleoperated demonstrations to learn a policy from the end-effector (\gls{eef}) trajectories. Their success metric is based on having the targeted fruit successfully approached, grasped, and placed; and they report a $72\%$ success rate. In \cite{van_de_ven_using_2024}, the authors explore \gls{lfd} for apple harvesting, decomposing the task into approach, grasp, detach, and place sub-tasks. They use an optically tracked handheld device to teleoperate a $6$~\gls{dof} robotic arm. Their dataset consists of \gls{eef} trajectories collected from all demonstrations. They reach their best performance using a Gaussian Mixture Model (GMM) with Gaussian Mixture Regression (GMR). The reported success rates are $70\%$ for approach-and-grasp, $71\%$ for detach-and-place, and $50\%$ for the complete operation, with failures primarily attributed to grasp inaccuracies. In \cite{kim_autonomous_2025}, the authors use \gls{lfd} for outdoor pepper harvesting. They collect over $300$ demonstrations with a handheld shear gripper, and record visual and proprioception information with an approach similar to the universal manipulation interface from \cite{chi_universal_2024}. They train a visuo-motor based diffusion policy to control a $6$~\gls{dof} manipulator endowed with the same shear gripper. They reach a $29\%$ success rate over $221$~trials. The authors claim that most failures were caused from inaccurate positioning of the peduncle in the gripper, likely because the vision model was trained for fruit detection, rather than peduncle detection.

These works demonstrate both the potential of \gls{lfd} in agricultural harvesting and the intrinsic difficulty of the task. Harvesting -- from approach to pick -- is a perception-rich experience, based not only in vision, but also in contact and force information. However, all previous examples are based only on visual-motor policies, and lack other data that could potentially enrich the trained policies. Specifically, none of the demonstrations from these works were driven by signals such as haptic and/or force feedback.


\section{Methodology}
\label{ch:methodology}

We teach a robot to imitate how humans harvest fruit, splitting the harvest task into three phases: (i) approach, (ii) contact, and (iii) pick. Each phase is characterized by distinct perception modalities and action scales. Visual input and large arm motions dominate during the approach to the fruit, tactile feedback and small motions dominate during contact, and force feedback and intermediate length motions dominate during the pick. We collect data from $374$ kinesthetic demonstrations (\cref{fig:intro}-\textit{Top}), in which a human physically guides a $7$~\gls{dof} robotic arm equipped with a robotic gripper to pick an artificial apple from an orchard proxy. The gripper is equipped with a camera and a time-of-flight sensor in the ``palm'', along with suction sensing, enabling it to autonomously grasp the fruit while the human steers the arm (\cref{fig:met_roboticsystem}). After each demonstration, the robot replays the joint trajectories (without human interaction) to eliminate manually-introduced force disturbances. We record data from both the arm and gripper for each robot-replayed demonstration. For each phase, we train a \gls{lstm} neural network to predict the \gls{eef} twist using the corresponding perception. Finally, we evaluate the trained models using the physical proxy with different apple and spur configurations.

\subsection{Data collection}

\noindent {\bf Robotic setup:}
We use a $7$ \gls{dof} Franka Research 3 (Munich, Germany) robotic manipulator to steer the pose of the custom gripper. Gravity compensation combined with the redundant \gls{dof} enables the human to drive the arm fluently \cite{ravichandar_recent_2020}. We equip the arm with the robotic gripper from \cite{Velasquez2025}, which uses suction cups and cam-driven fingers to grasp and secure the fruit. We use an upgraded version of the physical proxy from \cite{Velasquez2022} to mimic the characteristics of apple picking (e.g., separation forces, stiffness). Our robotic setup is shown in \cref{fig:met_roboticsystem}.

\noindent {\bf Physical proxy variations:} We configure the apple proxy with different apple-spur configurations to mimic conditions previously found in the field. We use four apples with different shapes, colors, and masses, and six spurs with different diameters, lengths, and stem separation forces (created from a magnet on the apple side replicating fruit detachment forces from field data \cite{Velasquez2025}). The spur ends are made of $3$D~printed PLA bushings with embedded magnets, and the spur body is made of flexible $3$D~printed TPU. We vary the spur geometry to mimic compliant-to-stiff apple attachment. Spur and apple variations are summarized in \cref{tab:met_proxy_variations}. We attach the apple-spur pair to a bushing fixed on a horizontal wooden branch, as shown in \cref{fig:met_roboticsystem}-\textit{Middle}. The branch is supported on both ends with compliant joints, with spring constants that mimic the branch stiffness from commercial trellis-based orchard systems. We used a single apple-spur pair for each demonstration, and placed it at one of four different locations along the branch (see locations A, B, C, and D in \cref{fig:met_roboticsystem}-\textit{Left}).

\begin{table}[!t]
\centering
\caption{Apple proxy variations during demonstrations}
\label{tab:met_proxy_variations}
\footnotesize
\begin{threeparttable}
\begin{tabular}{c p{3.8cm} c}
\toprule
\textbf{Component} & \textbf{Variation} & \textbf{Trials} \\
\midrule
Apple\tnote{a}
    & $82$ x $70$ / red--yellow / $173$~g & $197$ ($52.7\%$) \\
    & $81$ x $72$ / yellow / $160$~g     & $76$ ($20.3\%$) \\
    & $80$ x $70$ / yellow / $252$~g     & $56$ ($15.0\%$) \\
    & $80$ x $80$ / red / $254$~g        & $45$ ($12.0\%$) \\
    & \textbf{Total}               & \textbf{374 (100\%)} \\
\midrule
Spur\tnote{b}
    & 12 x 40 / 16.5 N  & 185 (49.5\%) \\
    & 6 x 60 / 16.5 N   & 57 (15.2\%) \\
    & 6 x 40 / 9.8 N    & 56 (15.0\%) \\
    & 6 x 20 / 26.6 N   & 37 (9.9\%) \\
    & 12 x 20 / 26.6 N  & 27 (7.2\%) \\
    & 6 x 60 / 26.6 N   & 12 (3.2\%) \\
    & \textbf{Total}               & \textbf{374 (100\%)} \\
\bottomrule
\end{tabular}
\begin{tablenotes}
\small
\item[a] Apple: diameter [mm] x height [mm] / color / mass
\item[b] Spur: diameter [mm] x length [mm] / stem magnet force
\end{tablenotes}
\end{threeparttable}
\end{table}

\noindent {\bf Kinesthetic demonstrations:} The user manually steers the robotic arm and gripper during the approach, contact, and pick phases (\cref{fig:intro}-\textit{Top}). The gripper's internal controller autonomously triggers suction and finger activation. This standardizes \gls{eef} actuation and reduces the task load on the human. The location of the base of the robot varied, but the starting pose always had the in-hand camera pointed at the proxy. The user was instructed to keep the gripper pointed at the apple and to vary the approach direction between demonstrations.  When the gripper \gls{tof} signal dropped below $5$~cm the internal controller triggered  air flow to generate vacuum at the suction cups. This also marked the start of the contact phase. The user was instructed to slow down and move the gripper towards the apple until at least one suction cup was engaged, then re-orient the gripper to engage the remaining suction cups. Once two suction cups were engaged, the gripper controller deployed the three cam-driven fingers. This marked the beginning of the pick phase. The user was instructed to wait until the fingers were deployed, then move the end-effector to reduce the stem-spur force and then ``pick'' the apple. The user was able to feel the forces the proxy exerted on the gripper through the steering wheel. Although the stem-spur joint was sometimes visible to the user, most of the time it was obscured by the gripper. The user marked the end of the demonstration by moving the end-effector over a designated location, at which point the fingers were retracted and the suction cups turned off automatically.  The arm's joint states were continuously recorded during each demonstration.

\noindent{\bf Robot replays:} 
The user replaced the apple and then triggered a kinematic replay of their demonstration (\cref{fig:intro}-\textit{Bottom}). This is when the data was actually recorded {\em without} human-induced forces \cite{lee_learning_2015, gao_learning_2019, li_how_2025}. The recorded data and capture rates are summarized in \cref{tab:sensor_filters}. We record the F/T wrench at the wrist flange and pose of the \gls{eef}, RGB images and range-distance from, respectively, the gripper's in-hand camera and \gls{tof} sensor. Additionally, we record the air pressure from each suction cup.


\begin{figure}
    \centering
    \vspace{0.25cm}
    \includegraphics[width=1.0\linewidth]{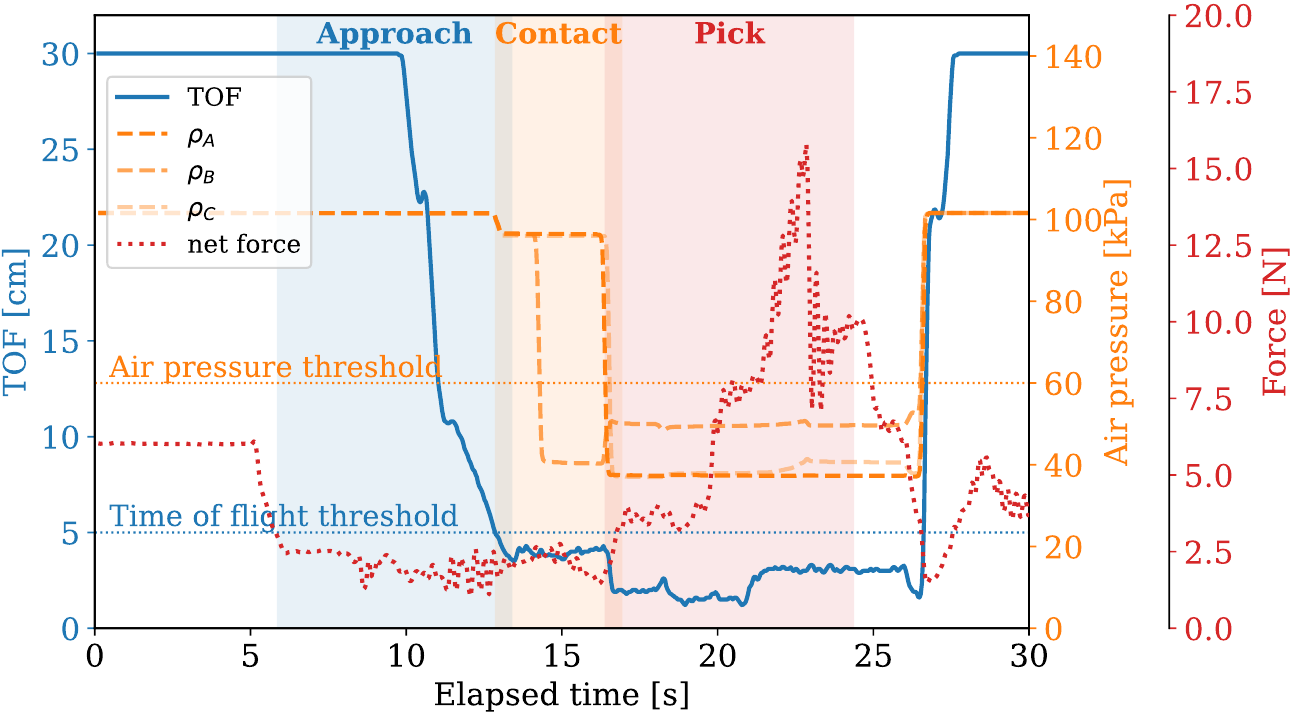}
    \caption{Timeseries of signals used to split each demonstration into approach, contact and pick phases. We use the instance when the \gls{tof} falls below a $5$~cm threshold to mark the approach-phase end and the contact-phase start. The moment when at least two air pressure sensors fall below the $60$~kPa threshold marks the contact-phase end and the pick-phase start. Finally, we define the end of the pick phase $2$~s after the \gls{eef} net force peaks.}
    \label{fig:met_timeseries}
\end{figure}

\begin{table*}[t]
    \centering
     \vspace{0.5cm}
    \caption{Perception channels and filtering pipeline.}
    \label{tab:sensor_filters}
    \small
    \begin{threeparttable}
    \begin{tabular}{llllllll}
        \toprule
        Component & Sensor & State & Dimension & Units & Rate & Offline filter\tnote{a} & Online filter\tnote{b} \\
        \midrule

        Arm
        & Joint angles           & $q$       & $\mathbb{R}^7$             & rad    & 1 kHz & -                              & - \\
        & $\rightarrow$ Twist     & $T_\mathrm{w}$      & $\mathbb{R}^6$             & m/s, rad/s & 1 kHz & H (11, 3) + B (4, 10)         & - \\
        & Wrench                  & $F$       & $\mathbb{R}^6$             & N, N$\cdot$m & 1 kHz & H (21, 3) + B (4, 4)         & EMA ($\alpha$ 0.06) \\

        \midrule

        Gripper
        & Time of flight          & $d_{\mathrm{tof}}$       & $\mathbb{R}$               & mm         & 30 Hz & G (1.0)                        & EMA ($\alpha$ 0.75) \\
        & Air pressure (x3)       & $\rho$  & $\mathbb{R}^3$             & hPa        & 30 Hz & G (1.0)                        & EMA ($\alpha$ 0.75) \\
        & Image                   & -       & $\mathbb{R}^{640\times480\times3}$ & pixel   & 30 Hz & YOLOv8 pooled                   & - \\
        & $\rightarrow$ Layer 15  & $I_{\mathrm{lat}}$       & $\mathbb{R}^{64}$          & -          & 30 Hz & G (2.0)                        & EMA ($\alpha$ 0.65) \\

        \midrule

        Apple pose
        & -                 &$P_\mathrm{a}$  & $\mathbb{R}^3$             & m          & -     & -                              & - \\

        \bottomrule
    \end{tabular}

    \begin{tablenotes}
        \footnotesize
        \item[a] H: Hampel filter (window size, $\sigma$). 
        B: Butterworth filter (order, cutoff frequency). 
        G: Gaussian filter ($\sigma$). 
        \item[b] EMA: Exponential Moving Average.
    \end{tablenotes}
    \end{threeparttable}
\end{table*}


\begin{figure*}[!t]
    \centering
    \includegraphics[width=0.95\linewidth]{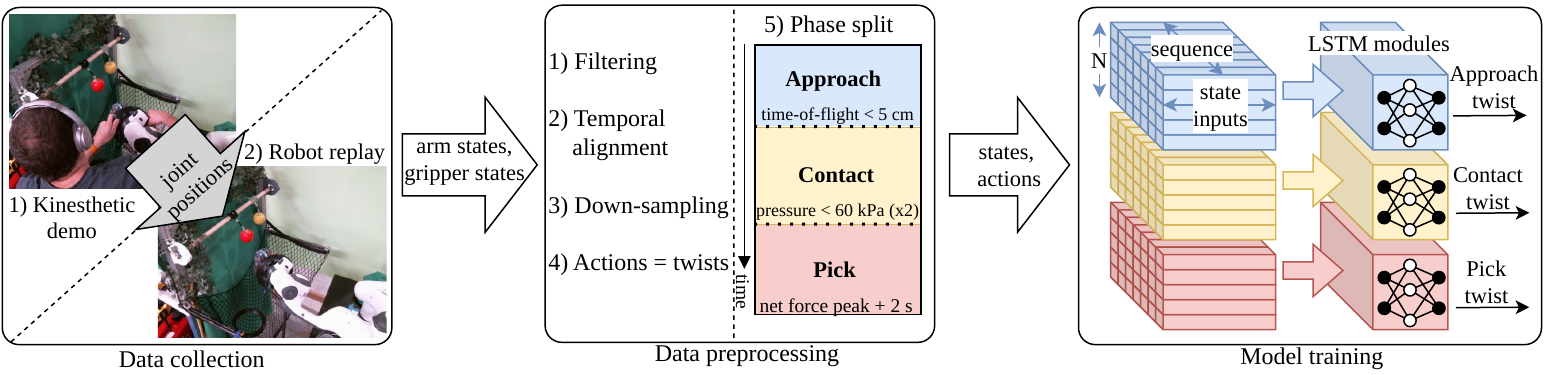}
    \caption{Model training pipeline. \textit{Data collection:} Data is captured during the robot replay of the kinesthetic demonstration. \textit{Data pre-processing:} All channels are filtered to reduce Gaussian noise and spikes. Next, all channels are downsampled and temporally aligned with the time stamp from the camera. Next, actions are derived from the rate of change of the \gls{eef} pose. Finally, the demonstration dataset is split into approach, contact and pick phases. \textit{Model training:} Three \gls{lstm} modules are trained on a subset of the training data to predict the \gls{eef} twist during each harvest phase.} 
    \label{fig:met_pipeline}
\end{figure*}

\subsection{Data pre-processing}
\label{subch:met_data_pre}
\noindent {\bf{Image:}} We use a pre-trained YoloV8 \gls{cnn} to reduce the size of the raw camera image to its latent space representation. We extract a $64$ feature pooled vector from the \gls{cnn}'s $15th$ layer, which is widely used for high-level features (e.g., edges) \cite{zeiler_visualizing_2014}. The Yolo model was originally trained for fruit detection in the real world. We use the latent space (rather than the bounding boxes) in order to provide a more continuous representation (the bounding boxes jump around). 

\noindent {\bf Filtering and down-sampling:} We remove Gaussian noise and signal glitches from the channels before training our model using the filters shown in \cref{tab:sensor_filters}. Additionally, we downsample and temporarily align all channels using the timestamps from the camera (which has the lowest sampling rate of all the sensors, at $30$ frames per second).

\noindent {\bf Actions:} We define actions as the rate of change of the \gls{eef} pose, not the arm's joint angles. This removes the dependency on the arm configuration. For the reference frame center we chose a point $22$~cm along the $z$-axis of the arm's link, which corresponds to the center of the grasp (see \gls{tcp} of \cref{fig:met_roboticsystem}-\textit{Right}). Change in position is directly converted into $\Delta pos_x$, $\Delta pos_y$, and $\Delta pos_z$. Change in orientation is converted into Euler angles ($\Delta ori_x$, $\Delta ori_y$,  $\Delta ori_z$) which is safe since the relative pose change is small. Next, we multiply the deltas by the pose sampling frequency (1 kHz) to obtain the twist $T_w$ ($3$ linear velocities in m/s, $3$ angular velocities in rad/s). 

\noindent {\bf Phase split and crop:} We split each demonstration into three different phases (\cref{fig:met_timeseries}) in order to i) normalize the demonstration's elapsed time, ii) allocate different perception for each phase, and iii) keep channels within scales characteristic of each phase. For instance, the twist $T_w$ is significantly lower during the contact phase compared to the approach and pick phases. 

The approach-contact phase split happens when the \gls{tof} drops below $5$~cm threshold (the minimum of the \gls{tof} sensing range). We define the start of the approach phase as $8$~s prior to the split. This is sufficiently long to capture the start of the user moving the robot while eliminating any initial delays.

The contact-pick phase split happens when two suction cups are engaged. We define a suction cup as engaged when the air pressure falls under a $60$~kPa threshold\cite{VELASQUEZ2025326}; in our experiments two suction cups were sufficient to establish a secure grasp. Experimentally, for some approaches trying to engage all three cups resulted in an arm configuration that was too close to a singularity and made the picking motion challenging. 

To mark the end of the pick we first find when the \gls{eef} net force peaks. We add an additional $2.0$~s to this time point to allow for forces to settle.

In all cases we add a $1$~s overlap, i.e., the approach phase contains the first $1$~s of the contact phase, the contact phase has the last $1$~s of the approach and the first $1$~s of the pick, and the pick the last $1$~s of the contact phase.

\noindent {\bf Estimated apple pose:} We define an estimated apple pose $P_a$ by placing the gripper so its grasp point (shown in \cref{fig:met_roboticsystem}) is at the center of the apple (approximately). This pose is relative to the base of the robot. Our assumption is that --- in the field --- approximate apple positions would be provided by a separate fruit localization procedure.

\subsection{Recurrent model}
We frame the harvesting task as a supervised learning problem where \gls{eef} twist predictions are compared against the \gls{eef} twist from demonstrations. Our approach was to begin with the simplest models (e.g., random forest or feed forward neural network) and minimal data inputs and increase complexity and data size until predictions were approximately correct. Increasing the number of time steps in the state space improved the performance of the simpler models, but we saw more substantial improvement with a \gls{rnn}-based model (\gls{lstm}), indicating that incorporating ``memory'' in the model is important. 



\noindent {\bf Input states for each phase:} The full dataset contains 5 possible perception channels (\cref{tab:sensor_filters}) for a possible input state of size $6+1+3+64+3=77$. We performed an ablation study for each phase, using the loss functions as the evaluation metric (\cref{fig:res_losses}), to determine the most effective combination.  

Note that the full dataset contained $N=374$ demonstrations, but some of the replays failed to capture pressure signals ($18$) or hit singularities where the wrench was undefined ($55$).  

\textit{Approach state $\mathbf{s}_\mathrm{ap}$:} We experimented with different combinations of every channel except air pressure sensors and the wrench. Using all three channels (time of flight, image latent space, and estimated apple position) produced the model with the best loss.

\textit{Contact state $\mathbf{s}_\mathrm{ct}$:} We experimented with different combinations of every channel except the image latent space (since there was nothing to see) and wrench forces (the observed forces and torques were too small). 


\textit{Pick state $\mathbf{s}_\mathrm{pk}$:} We experimented with different combinations of every channel except the image latent space (again, nothing to see). 

\textit{Actions $\mathbf{a}$:} Finally, the actions across all phases $a_{i,t}$ consist of a twist $T_w \in \mathbb{R}^{6}$.







\noindent {\bf Neural-network architecture}
We used a general \gls{lstm} architecture for all phases, but with a different number of hidden layers $L$, each of a size $H$, and a sequence length $T$. The outer hidden layer is further connected to two fully connected layers. The first fully connected layer has one hidden layer of $H/2$ and a second one of $H/4$ units; whereas the second layer has one hidden layer of $H/4$ units and a second one of $6$ units, matching the twist dimension. Moreover, we use a final ReLU activation layer for nonlinear approximations. We trained all models using batches of data (stochastic), a learning rate of $0.5e^{-4}$, and a stochastic gradient-based optimization algorithm (Adam). We used a $85/15$ split for training and test data.

We chose the $L, H, T$ parameters using the Mean-Squared-Error loss function as the metric. We varied $L$ between one, two and three layers. We varied $T$ from $10$ to $50$, by increments of $10$, for the approach and pick phases (which had longer durations) and from $2$ to $10$ (increment 1) for the contact phase. The best set of parameters are shown in \cref{tab:dataset_lstm_stats}. Not surprisingly, the longer the phase duration, the larger the sequence dataset, and hence a more complex \gls{lstm} is needed.

The full ablation study evaluated the different state spaces in conjunction with the different \gls{lstm} parameters. 

\begin{figure*}[!t]
    \centering
    \vspace{0.5cm}
    \includegraphics[width=0.95\linewidth]{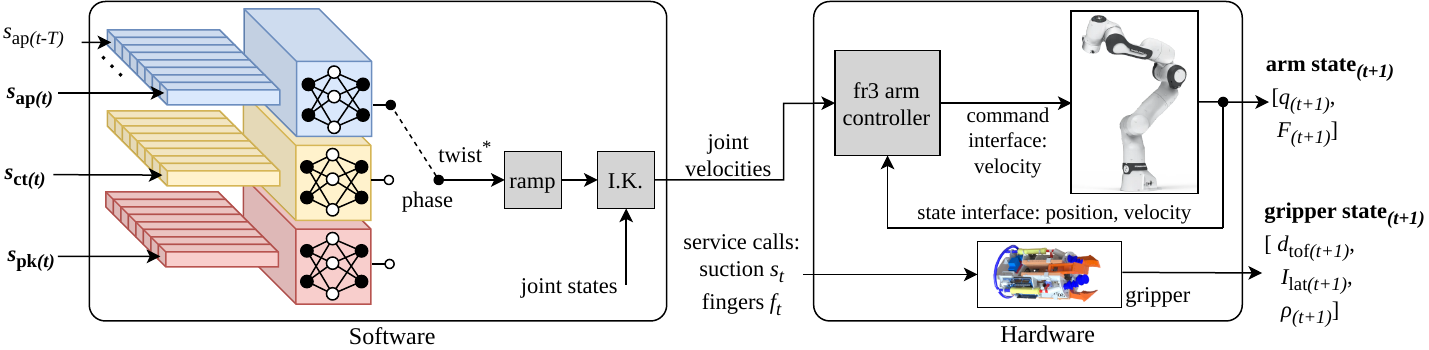}
    \caption{Online implementation and control of the robotic system. \textit{Left:} The approach, contact and pick controllers (\textbf{$s_{ap}$}, \textbf{$s_{ct}$}, and \textbf{$s_{pk}$} respectively) are triggered in order. Each controller receives data from the designated perception channels and outputs a twist. The twist is linearly ramped and sent to the MoveIt2 servo node, which converts it into a joint velocity command. \textit{Right:}  The arm controller receives joint velocity commands and maps them into joint velocity commands. A separate ROS2 node detects the phase transition events and triggers the suction cups and fingers.}
    \label{fig:met_implementation}
\end{figure*}

\subsection{Real world testing}
Since the controller for each phase is independent of the other, with clear transition points, we evaluate each phase independently. The start position for the approach phase was similar (pointed at the proxy) but not identical to any demonstration trials.

To convert the twist output by the \gls{lstm} controller we use the \textit{servo node} in MoveIt2. This node uses inverse differential kinematics to map the twist velocities to joint velocities, avoiding self collisions and singularities. Refer to \cref{fig:met_implementation} to see the online transition from phase states into arm joint velocity commands.

The approach controller is labeled successful when the gripper's \gls{tof} distance is $<5$cm. We also measure the distance of the center of the gripper to the estimated center of the apple. The approach phase is successful if the apple is rigidly held in the fingers after they are deployed. The pick is successful if the apple detaches at the stem-spur junction. 

We also recorded if the gripper made contact with any part of the proxy other than the apple itself.

The apple-spur combinations were chosen at random from the ones in \cref{tab:met_proxy_variations} (four different apple-spur combos, each at four different poses A, B, C and D as depicted in \cref{fig:met_roboticsystem}-\textit{Left}). Each trial was run three times for a total of 48 trials.

\section{Results and Discussion}
\label{ch:results}
\begin{figure}
    \centering
     \vspace{0.25cm}
    \includegraphics[width=1\linewidth]{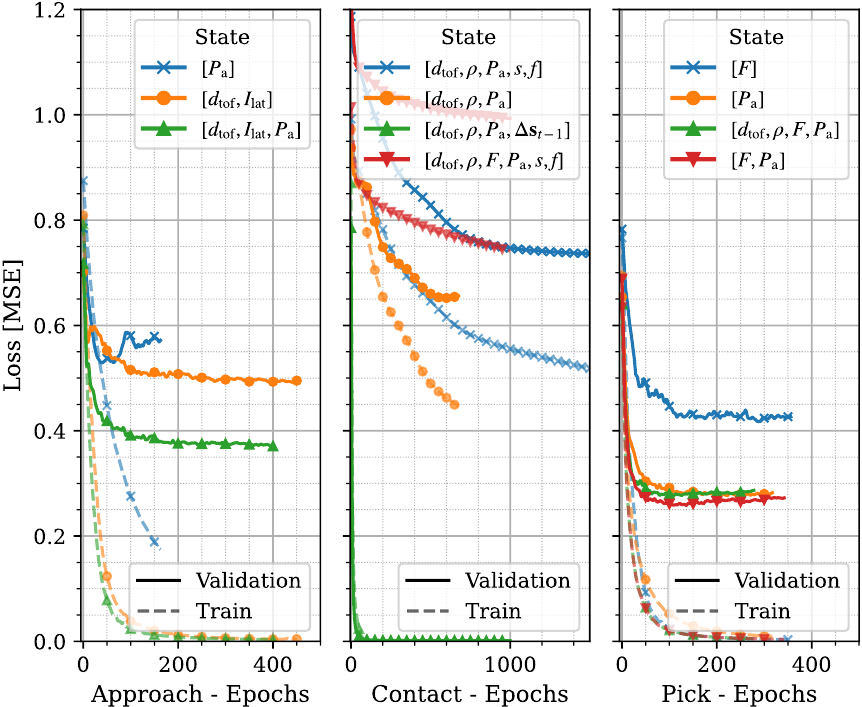}
    \caption{LSTM training and validation loss for each phase trained with different combinations of perception channels. Shown are the best-performing LSTM models for each input combination. Dashed lines are losses for the training data set, while sold lines show results for the validation set. }
    \label{fig:res_losses}
\end{figure}

We present results for training each \gls{lstm} first, then the physical trials on the robot. 

In this section we analyze the validation loss obtained with the feature ablation study and the performance of the robot with online-inference. Among the three phases, the pick phase achieved the lowest validation loss of $0.25$, followed by the approach phase at $0.35$, and finally the contact phase with a validation loss of $0.64$, as shown in \cref{fig:res_losses}. We summarize the best \gls{lstm} configuration obtained for each phase in \cref{tab:dataset_lstm_stats}. We performed $60$ real-world trials, obtaining success rates of $95\%$, $88\%$, and $97\%$ during the approach, contact, and pick phases, respectively; and $83\%$ across the complete harvesting cycle.



\setlength{\tabcolsep}{3pt} 
\begin{table}[!t]
\centering
\caption{Dataset statistics and LSTM configuration per phase}
\label{tab:dataset_lstm_stats}
\footnotesize
\begin{threeparttable}
\begin{tabular}{l c c c c c c}
\toprule
\textbf{Phase} & $\mathbf{\textit{N}}$ & 
\begin{tabular}{c}\textbf{Duration}\\\textbf{(s)}\end{tabular} &
\begin{tabular}{c}\textbf{Samples}\\\textbf{/ trial}\end{tabular} &
\textbf{Seq.\tnote{a}} &
\begin{tabular}{c}\textbf{State}\\\textbf{Size}\end{tabular} &
\begin{tabular}{c}\textbf{LSTM}\\\textbf{($L$, $H$, $T$)\tnote{b}}\end{tabular} \\
\midrule
Approach & 374 & 9.65 (0.24) & 290 & 93.3k & 69 & 2, 1024, 40 \\
Contact  & 356 & 2.31 (0.68) & 69  & 23.6k & 7 & 3, 64, 3 \\
Pick     & 261 & 7.29 (1.90) & 218 & 44.0k & 9  & 2, 1024, 50 \\
\bottomrule
\end{tabular}
\begin{tablenotes}
\small
\item[a] Sequences = $N *(Duration*30\ \mathrm{Hz}-T)$  
\item[b] Number of layers ($L$), hidden size ($H$), sequence length ($T$)
\end{tablenotes}
\end{threeparttable}
\end{table}

\subsection{Ablation study}
Refer to \cref{fig:res_losses}. The losses shown are for the best choice of \gls{lstm} parameters for each input state combination.

\noindent {\bf Approach.} The ablation analysis showed that the best approach results were obtained with a state representation that used the time of flight, camera, and estimated apple poses (\cref{fig:res_losses}-\textit{Left}), and using a \gls{lstm} (L=2, H=1024, T=40). The estimated apple location helps to prevent drift. The final {\em orientation} of the gripper relative to the apple, however appears to be influenced by the image/training data.

\noindent {\bf Contact.} The best results were obtained with a state representation that used the time of flight, estimated apple position, and air pressure sensors, using a (L=3, H=64, T=3) \gls{lstm}. The wrench signal was too noisy relative to the observed forces and torques to be useful. As shown in \cref{fig:met_timeseries}, the air pressure signals during the suction engagement drop significantly within $10$~ms (i.e., vacuum is fast). This is a large change over a short duration when compared to the other signals. 

\noindent {\bf Pick.} The best pick results occurred with a state representation that used the wrench and estimated apple position with a (L=2, H=1024, T=50) \gls{lstm}. 


\begin{figure*}
    \centering
    \vspace{0.5cm}
    \includegraphics[width=0.95\linewidth]{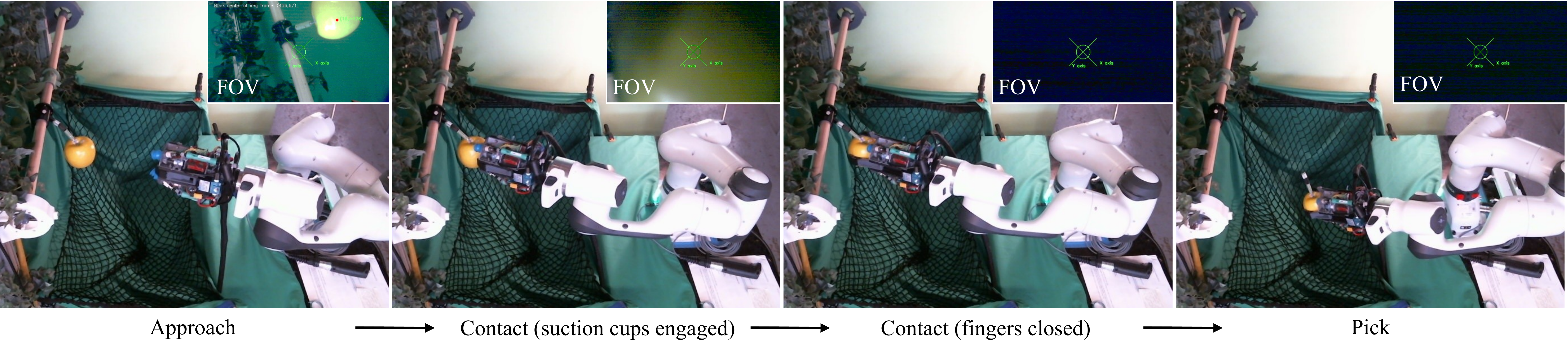}
    \caption{Frame sequence of a successful harvesting trial with online inference of the \gls{eef} twist during each phase. The field of view (FOV) from the in-hand camera is shown at the top-right corner of each frame. \textit{Approach:} The arm starts with a random configuration with the fruit within the camera's \gls{fov}. \textit{Contact (suction cups engaged):} Once the \gls{eef} approaches the fruit and reaches a $5$~cm distance, a service call $s$ activates the vacuum on the suction cups. The arm then proceeds with the contact-phase twist. \textit{Contact (fingers closed):} When at least two of the three suction cups engage, a service call $f$ deploys the \gls{eef} cam-driven fingers to stabilize the grasp. \textit{Pick}: Finally, the arm performs the pick trajectory until the fruit detaches from the proxy.}
    \label{fig:res_frames}
\end{figure*}

\begin{figure}
    \centering
    \includegraphics[width=1\linewidth]{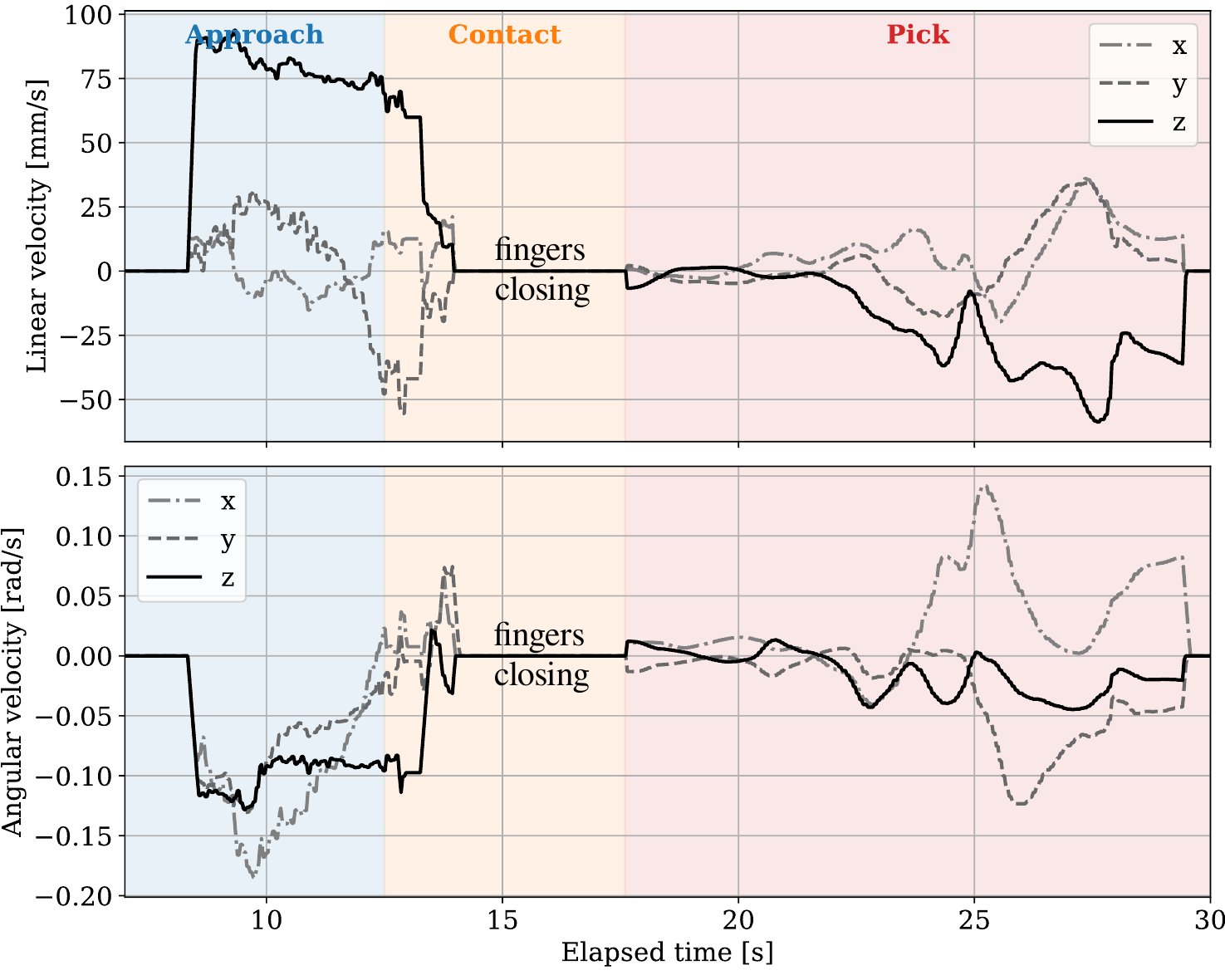}
    \caption{Linear (Top) and angular (Bottom) twist predictions during approach, contact, and pick phases from a successful trial. The approach twist is characterized by a relatively large linear twist in $+z$. During the contact phase, the twist slows down to procure a gentle engagement between the suction cups and the fruit, and remains steady until the gripper secures the fruit with the fingers. Once closure is achieved, motion resumes and transitions into the pick phase, characterized by a relatively large linear twist in $-z$ and large angular twist.}
    \label{fig:res_predicted_twist}
\end{figure}

\begin{table}[t]
\centering
\vspace{0.25cm}
\caption{Success rates across harvesting phases}
\resizebox{\columnwidth}{!}{
\begin{tabular}{lccc p{4.0cm}}
\hline
\textbf{Phase} & 
\shortstack{\textbf{Trials}} & 
\shortstack{\textbf{Valid}\\\textbf{Trials}} & 
\shortstack{\textbf{Success}\\\textbf{Rate}} & 
\textbf{Notes} \\
\hline
Approach   & $63$ & $60$ & $57$ ($95\%$) & \makecell[l]{Approached fruit from the side} \\[6pt]

Contact    & $57$ & $50$ & $44$ ($88\%$) & \makecell[l]{4 (8\%) finger--stem collisions \\ Six failures with yellow apples} \\[6pt]

Pick       & $50$ & $44$ & $43$ ($97\%$) & \makecell[l]{5 (11\%) apples picked with spur \\ One fruit slipped} \\[6pt]

End-to-End & $63$ & $53$ & \textbf{$44$ ($83\%$)} & -- \\
\hline
\end{tabular}
}
\label{tab:phase_results}
\end{table}

\subsection{Real robot performance}
We performed $60$ trials using the online implementation scheme shown in \cref{fig:met_implementation}, and summarized the results in \cref{tab:phase_results}. 

\noindent {\bf Approach:} The robotic arm achieved $57$ successful approaches out of $60$ attempts ($95\%$). During the three failures, the \gls{eef} approached the apple from the side. We hypothesize that this behavior is due to a mismatch between the user's and the gripper's camera view during the kinesthetic demonstrations, which resulted in side-approaches. The net-distance between the \gls{tcp} and the fruit location $P_a$ was $39.17~(34.89)$~mm, and $21.86~(13.65)$~mm on the \gls{tcp} x-y plane, across all trials. This precision on the x-y plane is close to the limits of the gripper passive compliance claimed in \cite{Velasquez2024} when moving towards the fruit with a straight trajectory; hence, this tolerance should play in favor during the contact phase. 

\noindent {\bf Contact:} For this phase, we only considered the $57$ trials where the arm successfully approached the fruit. From this set, we also neglected seven trials with arm issues (e.g., singularities, position limit) or gripper issues (suction or fingers failed to trigger). The contact succeeded in $44$ out of the $50$ valid trials. All the failed trials happened when the yellow colored apple was used. This could be improved by training the Yolo model with yellow apples too.

\noindent {\bf Pick:} The pick succeeded in $43$ out of the $44$ valid attempts. In the single failed trial, the apple slipped out from the gripper fingers. 

Another issue that we encountered during the online trials was singularities. When the arm configuration was near a singularity, the inverse kinematics solver slowed the joint velocities. This caused a mismatch between the twists inferred from the \gls{lstm} models and its respective mapping to joint velocities. Moreover, the wrench dropped to zero during singularities, because it is computed using the arm Jacobian. Hence, trials with singularities were neglected for the assessment of the pick-phase performance.

A frame sequence of a successful pick is shown in \cref{fig:res_frames}. Additionally, a time-series of the predicted twist is shown in \cref{fig:res_predicted_twist}.
In general, it was beneficial to learn the twist in the task space. This resulted in robot-agnostic policies, and also in robustness against the different starting robot-poses.

\section{Conclusion}
\label{ch:conclusion}
In this work we demonstrated a kinodynamic demonstration-based learning pipeline for robotic selective fruit harvesting. We collected data from $374$ kinesthetic demonstrations using a $7$~\gls{dof} robotic arm endowed with a robotic gripper designed for fruit harvesting. We split the harvesting task into approach, contact and pick phases, and used different state representations for each phase. We train a \gls{lstm} model for each phase to learn the \gls{eef} twist at the task space. We also performed an ablation study for each phase. The approach phase model achieved its best validation loss when trained with the signals from time-of-flight and camera located on the gripper, and the prior knowledge of the apple location. The contact phase model achieved its best validation loss when trained with the signals from time-of-flight and air pressure sensors located on the gripper, and the apple location. Finally, the pick phase model achieved its best validation loss when trained with the \gls{tcp} wrench, and the apple position prior to the pick. We assessed the performance of our phase-based policy by running $60$ in-lab trials with our robotic system. The success rates achieved during approach, contact and pick phase were $95\%$, $88\%$, and $97\%$ respectively; and $83\%$ across the complete harvesting cycle. One caveat of our phase-based training is the need to train a model for each phase. However, this also means that kinesthetic demonstrations can be collected for each phase individually.

For future work, we will also enhance our data collection by (i) using an Augmented Reality helmet and displaying the camera during the kinesthetic demonstrations, (ii) increasing the dataset with a larger apple-spur poses and cluster configuration, (iii) exploring different pick patterns (e.g., twist-and-pull), and (iv) using a F/T sensor at the \gls{eef} to avoid zero-drops from wrench when the arm is near singularities. From the model training perspective, we plan to compare the performance of our \gls{lstm}-based policies with other benchmarks (e.g., diffusion policies).

\section*{ACKNOWLEDGMENT}
The primary author thanks 
the Fulbright-Colombia and Minciencias-Colombia
for their financial support. We also thank 
Kodi Clair for the help with kinesthetic demonstrations.

\bibliographystyle{IEEEtran}
\bibliography{references}

\end{document}